\documentclass[times,review,10pt]{elsarticle}

\usepackage{amssymb}
\usepackage{amsmath}

\usepackage{tabularx}
\usepackage{booktabs}
\usepackage{multirow}
\usepackage{pifont}
\usepackage{makecell}
\newcommand{\cmark}{\ding{51}}
\newcommand{\xmark}{\ding{55}}

\journal{Pattern Recognition}

\begin{document}

\begin{frontmatter}



\title{Human-in-the-Loop Dual-Branch Adaptation for Point Cloud Semantic Segmentation Under Domain Shift and Class Mismatch}


\author[aff1]{Peng Zhang}
\ead{zhangpeng@njust.edu.cn}

\author[aff1]{Yixin Gu}

\author[aff1]{Jinsheng Sun}

\author[aff2]{Weiqing Li}

\author[aff1]{Zhiyong Su\corref{cor1}}
\ead{su@njust.edu.cn}
\cortext[cor1]{Corresponding author}

\affiliation[aff1]{organization={School of Automation, Nanjing University of Science and Technology},
            addressline={No.200 Xiaolingwei Street}, 
            city={Nanjing},
            postcode={210094}, 
            state={Jiangsu},
            country={China}}
            
\affiliation[aff2]{organization={School of Computer Science and Engineering, Nanjing University of Science and Technology},
            addressline={No.200 Xiaolingwei Street}, 
            city={Nanjing},
            postcode={210094}, 
            state={Jiangsu},
            country={China}}

\begin{abstract}
Deploying point cloud semantic segmentation models in real-world environments requires handling concurrent domain shift and class mismatch.
However, existing methods typically focus on either known-class generalization or intra-domain label space expansion.
To address this limitation, we propose Human-in-the-loop Dual-Branch Adaptation (HDBA), a framework that enables pre-trained models to jointly segment base and novel classes under domain shift.
Guided by sparse point-level annotations on the test point cloud, HDBA employs two independent branches to accommodate the different adaptation requirements of base and novel classes and reduce their mutual interference.
The base-class branch combines pre-trained classifier weights with scene-specific prototypes to preserve learned class knowledge.
The novel-class branch constructs novel-class prototypes from human annotations and multiple prototypes for an auxiliary non-novel class using base-branch predictions.
Both branches are iteratively optimized using superpoint-based adaptation objectives that extend point-level supervision and regularize feature distributions.
HDBA then fuses dual-branch predictions using the auxiliary non-novel class probability to alleviate prediction bias caused by prototype discrepancies.
The fused predictions are returned for user evaluation and further annotation, enabling progressive refinement.
Experiments on bidirectional adaptation between S3DIS and ScanNetv2 demonstrate the effectiveness of HDBA in adapting pre-trained models to real-world environments.
\end{abstract}



\begin{keyword}
Point clouds \sep Test-time adaptation \sep Open-world segmentation \sep Human-in-the-loop



\end{keyword}

\end{frontmatter}



\section{Introduction}
\label{sec:introduction}
Recent advances in deep learning have substantially improved point cloud semantic segmentation.
However, most existing methods~\cite{qi-2017-nips,wang-2019-tog,zhao-2021-iccv,lai-2022-cvpr,jiao-2027-pr} are developed under an idealized closed-world setting, where test point clouds are assumed to share the same data distribution and label space with the training data.
In real-world environments, test point clouds may exhibit domain shift and contain novel classes due to variations in acquisition conditions and scene characteristics.
The coexistence of domain shift and class mismatch poses significant challenges for pre-trained models in segmenting incoming real-world point clouds.

Existing methods typically address domain shift through model adaptation.
Unsupervised domain adaptation~\cite{li-2023-cvpr,chen-2025-nips} relies on a pre-collected dataset of unlabeled target samples for offline adaptation, while the required target samples may be unavailable before deployment.
Test-time adaptation (TTA)~\cite{wang-2021-iclr,sun-2024-iclr} alleviates this requirement by updating pre-trained models directly using incoming test data.
Open-set adaptation~\cite{lee-2023-iccv,zou-2026-iclr} accommodates unknown classes that may appear in real-world environments by mitigating their adverse effects on known-class adaptation.
Interactive refinement~\cite{zhang-2026-eaai,liu-2026-eccv} focuses on intra-domain TTA guided by human-in-the-loop annotations to promote accurate segmentation of individual point clouds.
Nevertheless, these methods focus on improving segmentation of known base classes without enabling models to recognize individual novel classes.

Open-world segmentation methods address class mismatch by introducing novel-class knowledge into pre-trained models.
Class-incremental segmentation~\cite{xu-2024-cvpr,xu-2026-tpami} introduces novel-class knowledge through offline training on a pre-collected dataset containing novel-class annotations, limiting its flexibility when deployment environments are unknown in advance.
Open-vocabulary segmentation~\cite{peng-2023-cvpr,tao-2026-cvpr} introduces novel-class knowledge from external vision-language foundation models, whose substantial computational and memory demands can constrain practical deployment.
Human-in-the-loop open-world segmentation~\cite{zhang-2026-tcsvt} instead incorporates novel-class knowledge through sparse point-level annotations on individual test point clouds without offline training or external models.
However, these methods focus on label-space expansion while largely overlooking the effects of domain shift in real-world environments.

In this paper, we investigate point cloud semantic segmentation under concurrent domain shift and class mismatch to align with the real-world setting.
Following the human-in-the-loop paradigm~\cite{zhang-2026-tcsvt}, we incorporate novel-class knowledge into pre-trained segmentation models through sparse point-level annotations on individual test point clouds.
In this way, the class-level feature representations (i.e., prototypes) of novel classes are constructed from individual test point clouds, whereas base-class prototypes are learned from the entire training set.
When the two prototype sets are directly combined for joint classification, their distributional discrepancy can bias predictions towards novel classes, whose prototypes may be more closely aligned with the current point features.
Moreover, the point features of base and novel classes exhibit different distribution patterns.
Base-class features are explicitly optimized for class discrimination during pre-training, whereas novel-class features lack such optimization and exhibit limited inter-class separability.
Different distribution patterns can lead to mutual interference between base-class and novel-class adaptation with a shared feature extractor.
Together, these differences in prototype construction and feature distribution between base and novel classes constitute major challenges to model adaptation in real-world environments.

To address these challenges, we propose a novel Human-in-the-loop Dual-Branch Adaptation (HDBA) framework for point cloud semantic segmentation under domain shift and class mismatch.
The central idea is to adapt base and novel classes separately and coordinate their predictions for open-world segmentation.
To this end, we employ two adaptation branches with independent feature extractors optimized for base-class and novel-class segmentation, respectively.
The base-class branch combines pre-trained classifier weights with scene-specific prototypes to retain learned class knowledge and adapt its representations to the current test point cloud.
The novel-class branch constructs scene-specific prototypes for novel classes and an auxiliary non-novel class using sparse annotations and base-class predictions from the other branch, respectively.
We further formulate branch-specific superpoint-based adaptation objectives that exploit the local homogeneity prior to extend point-level supervision and regularize feature distributions.
Both branches minimize their respective objectives through low-rank adaptation and exchange predictions to provide auxiliary supervision.
After adaptation, we fuse the dual-branch predictions using a non-novel class probability from the novel-class branch to alleviate prediction bias caused by prototype discrepancies and obtain open-world segmentation results.
Experiments on bidirectional adaptation between S3DIS and ScanNetv2 demonstrate the effectiveness of HDBA in adapting pre-trained segmentation models to real-world environments.

Our main contributions are summarized as follows:
\begin{itemize}
    \item We propose HDBA, a human-in-the-loop framework that adapts pre-trained segmentation models under concurrent domain shift and class mismatch using sparse point-level annotations on the test point cloud.
    \item We employ two independent branches to reduce interference between base-class and novel-class adaptation, and fuse dual-branch predictions using a non-novel class probability to alleviate prediction bias.
    \item We formulate superpoint-based adaptation objectives for both branches to extend point-level supervision and regularize feature distributions.
\end{itemize}

\section{Related Works}

\subsection{Unsupervised domain adaptation}
Unsupervised domain adaptation (UDA) aims to transfer knowledge from a labeled source domain to an unlabeled target domain.
Existing UDA methods for point cloud semantic segmentation employ various strategies, including distribution alignment~\cite{li-2023-cvpr}, data-level adaptation~\cite{chen-2025-nips}, self-training~\cite{li-2024-pr}, and cross-modal learning~\cite{liang-2025-iccv}.
Although these methods improve cross-domain segmentation without target-domain annotations, their reliance on pre-collected target data for offline adaptation limits their flexibility in real-world deployment.

Test-time adaptation (TTA) alleviates this requirement by updating pre-trained models directly on incoming unlabeled test data.
Tent~\cite{wang-2021-iclr} introduces a fully test-time adaptation framework that optimizes normalization parameters by minimizing prediction entropy.
Subsequent works improve TTA through normalization calibration~\cite{mirza-2022-cvpr}, robust entropy minimization~\cite{niu-2023-iclr,park-2026-nips}, pseudo-labeling~\cite{sun-2024-iclr}, consistency regularization~\cite{chen-2023-cvpra}, and regularization against catastrophic forgetting~\cite{tan-2025-tpami}.
TTA methods in point cloud semantic segmentation adapt models through cross-modal guidance~\cite{cao-2023-iccv} or geometric priors~\cite{sun-2026-tip}.
Although these methods enable adaptation during deployment, they assume training and test data share the same label space.

Open-set adaptation relaxes this assumption by considering test data containing unknown categories.
Early approaches mitigate the influence of unknown samples through confidence-based filtering~\cite{lee-2023-iccv,gao-2024-cvpr} or prototype-based discrimination~\cite{li-2023-iccv} to separate unknown samples.
JAUM~\cite{wen-2026-pr} separates unknown samples through risk minimization guided by a theoretical target risk bound.
For point cloud semantic segmentation, GOOD~\cite{zou-2026-iclr} combines geometric priors with prototype modeling for unknown detection.
Nevertheless, these methods focus on known-class adaptation and unknown detection, without enabling models to recognize novel classes as distinct categories.

\subsection{Open-world semantic segmentation}
Open-world semantic segmentation extends the label space of a pre-trained model while preserving its ability to recognize previously learned classes.
Existing methods commonly formulate this process as unknown detection followed by incremental learning of newly annotated categories.
REAL~\cite{cen-2022-eccv} uses redundancy classifiers to detect unknown regions and incorporates newly annotated categories through incremental learning.
PDF~\cite{xu-2024-cvpr} combines uncertainty-based unknown detection with incremental knowledge distillation to progressively incorporate novel classes.
PointPDF V2~\cite{xu-2026-tpami} further considers continual open-world segmentation, maintaining the ability to detect remaining unknown categories across successive class-incremental updates.
HiPO~\cite{sur-2025-cvpr} employs hyperbolic prototype learning to support incremental segmentation with only a few annotated examples of novel classes.
These approaches rely on additional training on sufficient annotated samples of novel classes, which limits their flexibility when deployment environments are unknown in advance.

Open-vocabulary semantic segmentation relies on semantic knowledge from external vision-language foundation models to recognize categories beyond the annotated label space.
OpenScene~\cite{peng-2023-cvpr} distills dense vision-language features into 3D point representations to enable text-driven semantic segmentation.
Mosaic3D~\cite{lee-2025-cvpr} scales up this learning paradigm by constructing large-scale 3D mask--text pairs to train a language-aligned 3D foundation model.
GeoGuide~\cite{tao-2026-cvpr} incorporates geometric constraints to improve semantic consistency during vision-language knowledge distillation.
However, these methods require external vision-language models or 3D representations specifically trained for language alignment, which brings substantial computational and memory demands.

\subsection{Human-in-the-loop point cloud segmentation}

InterObject3D~\cite{kontogianni-2023-icra} pioneers interactive object segmentation directly in 3D point clouds, allowing users to specify objects of interest and refine their masks through positive and negative clicks.
Subsequent studies improve click encoding, interaction efficiency, and generalization.
AGILE3D~\cite{yue-2024-iclr} enables simultaneous segmentation of multiple objects through attention-based interactions among click queries and scene features.
Point-SAM~\cite{zhou-2025-iclr} trains a 3D promptable segmentation model with large-scale pseudo-labels generated by the external foundation models.
Easy3D~\cite{simonelli-2025-iccv} combines a sparse voxel encoder with a lightweight transformer decoder to improve efficiency and cross-domain generalization.
iClickSeg~\cite{yi-2026-pr} learns shape priors to enable interactive part segmentation across unseen object categories.
Despite these advances, these methods focus on segmenting regions or objects of interest rather than producing dense semantic predictions for an entire scene.

ISSR~\cite{zhang-2026-eaai} pioneers human-in-the-loop point cloud semantic segmentation by adapting off-the-shelf pre-trained models at test time using iterative corrective clicks.
InSeg~\cite{liu-2026-eccv} propagates corrective intent based on feature affinity, spatial connectivity, and object-level priors to construct region-level virtual supervision.
Although these methods improve segmentation through iterative corrective annotations, they remain restricted to the fixed label space of the pre-trained model and cannot correct errors caused by novel classes.
HOW-Seg~\cite{zhang-2026-tcsvt} addresses this limitation by constructing scene-specific prototypes with sparse annotations, enabling joint segmentation of base and novel classes without adapting the pre-trained model.
Nevertheless, its reliance on fixed pre-trained features limits its ability to handle the real-world domain shift.

\section{Method}
\label{sec:method}

\subsection{Problem definition}
\label{sec:problem_definition}

We consider human-in-the-loop point cloud semantic segmentation under concurrent domain shift and class mismatch.
Let $\mathcal C_{\mathrm{tr}}$ and $\mathcal C_{\mathrm{te}}$ denote the label spaces of the training data and the current test point cloud, respectively.
The base classes $\mathcal C_b=\mathcal C_{\mathrm{tr}}\cap\mathcal C_{\mathrm{te}}$ are shared between the training and test data, while the novel classes $\mathcal C_n=\mathcal C_{\mathrm{te}}\setminus\mathcal C_{\mathrm{tr}}$ are private to the test data.
Let $\mathbf P\in\mathbb R^{N\times d_0}$ be a test point cloud whose data distribution and semantic classes may differ from those of the training data, where $N$ is the number of points and $d_0$ is the input feature dimension.
The user provides sparse point-level annotations on $\mathbf P$, forming an accumulated annotation set $\mathcal A=\{(a_j,y_j)\}_{j=1}^{M}$ with $M\ll N$, where $a_j$ indexes an annotated point and $y_j$ is its semantic label.
We assume that each novel class present in $\mathbf P$ receives at least one point-level annotation in the first interaction round.
Subsequent annotations progressively correct segmentation errors.
Given a pre-trained closed-world segmentation model, our goal is to adapt it to $\mathbf P$ using $\mathcal A$ and obtain dense semantic predictions for both base and novel classes.

\begin{figure*}[t]
\begin{center}
\includegraphics[width=\linewidth]{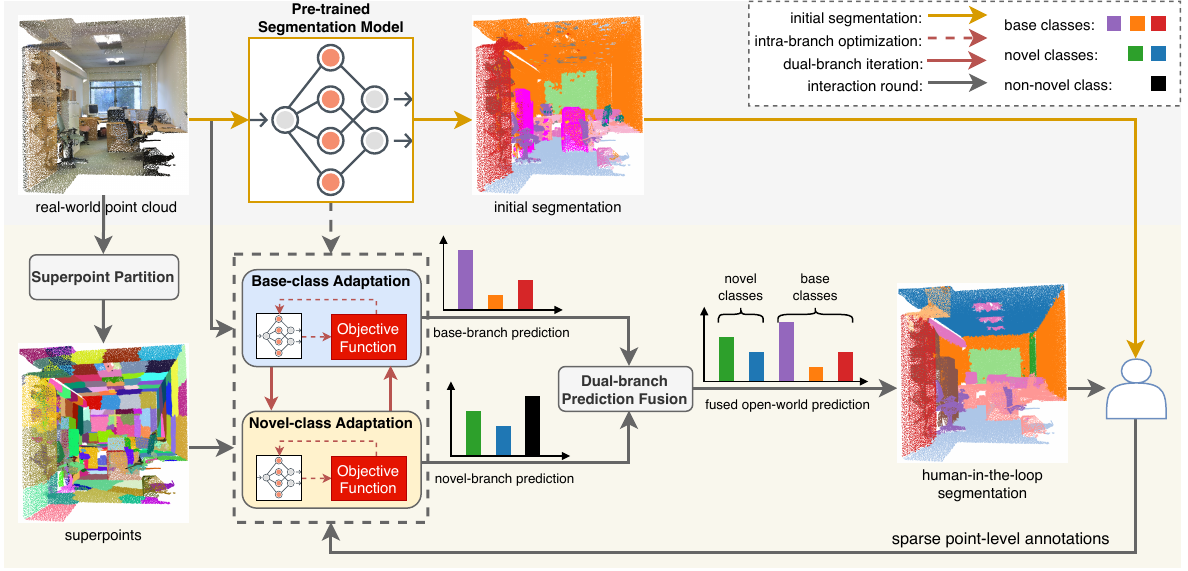}
\end{center}
\caption{Overview of HDBA.
Two independent branches adapt a pre-trained segmentation model for base-class and novel-class adaptation.
Guided by point-level annotations, the two branches perform superpoint-based adaptation and exchange predictions for auxiliary supervision.
After adaptation, their predictions are fused to obtain open-world segmentation results for human evaluation and further annotation.}
\label{fig:hdba_overview}
\end{figure*}

\subsection{Overview}
\label{sec:overview}

Figure~\ref{fig:hdba_overview} illustrates the overall framework of HDBA.
Given an input point cloud, we obtain an initial segmentation using the pre-trained model and partition the point cloud into superpoints.
Based on the initial segmentation, the user provides sparse point-level annotations to correct segmentation errors and introduce novel classes.
Guided by these annotations, two adaptation branches with independent feature extractors are optimized for base-class and novel-class segmentation, respectively.
Both feature extractors are initialized from the same pre-trained model and equipped with independent low-rank adaptation (LoRA) modules~\cite{hu-2022-iclr}.
The base-class branch retains the pre-trained label space, while the novel-class branch distinguishes the introduced novel classes from an auxiliary non-novel class.
Each interaction round comprises several dual-branch iterations.
Within each iteration, we first adapt the base branch using stored novel-branch predictions when available, and then adapt the novel branch using the updated base-branch predictions.
After the dual-branch iterations are completed, their adapted predictions are fused to obtain open-world segmentation results, which are returned to the user for evaluation.
The user provides additional annotations in subsequent interaction rounds to progressively refine the segmentation.
This process continues until the user is satisfied with the segmentation results or the annotation budget is exhausted.

\subsection{Superpoint partition and deconfusion}
\label{sec:superpoints}
We divide the input point cloud into superpoints, following the graph-based partitioning approach in~\cite{landrieu-2018-cvpr}.
These superpoints group spatially connected points with similar geometric and appearance attributes, providing locally coherent units for segmentation.
However, some points remain unassigned to any superpoint since small components are discarded during partitioning.
To address this issue,  in each adaptation branch, we assign each unassigned point to the superpoint with the most similar mean feature, using cosine similarity.
We denote the completed initial partition in branch $r\in\{b,n\}$ by
\begin{equation}
\bar{\mathcal S}_r
=
\left\{\bar S_{r,k}\right\}_{k=1}^{K_0},
\label{eq:initial_superpoint_partition}
\end{equation}
where $\bar S_{r,k}$ denotes the point-index set of the $k$-th superpoint in branch $r$, and $K_0$ is the number of superpoints.

A superpoint may contain points from different classes, since geometric and appearance similarities do not necessarily imply semantic consistency.
When a superpoint contains annotations from different classes, assigning a single label to the entire superpoint would confound the supervision from annotations.
To address this confusion, we subdivide the superpoint according to the annotations.
Within the superpoint, we group unannotated points with annotated points based on their feature similarities, resulting in deconfused superpoints corresponding to the number of classes in human annotations.
We denote the deconfused superpoint partition in branch $r\in\{b,n\}$ by
\begin{equation}
\mathcal S_r=\{S_{r,k}\}_{k=1}^{K_r},
\label{eq:deconfused_superpoint}
\end{equation}
where $K_r$ is the number of deconfused superpoints.
Each superpoint feature is computed by averaging its point features:
\begin{equation}
\mathbf h_{r,k}
=
\frac{1}{n_{r,k}}
\sum_{i\in S_{r,k}}\mathbf f_{r,i},
\label{eq:superpoint_feature}
\end{equation}
where $\mathbf f_{r,i}$ is the feature of point $i$ in branch $r$, and $n_{r,k}=|S_{r,k}|$ is the number of points in superpoint $S_{r,k}$.
We denote the superpoint index of point $i$ by $\pi_r(i)$, such that $i\in S_{r,\pi_r(i)}$.
After each parameter update, we repeat superpoint completion and deconfusion using the updated point features and recompute the superpoint features.

\begin{figure*}[!t]
\begin{center}
\includegraphics[width=\linewidth]{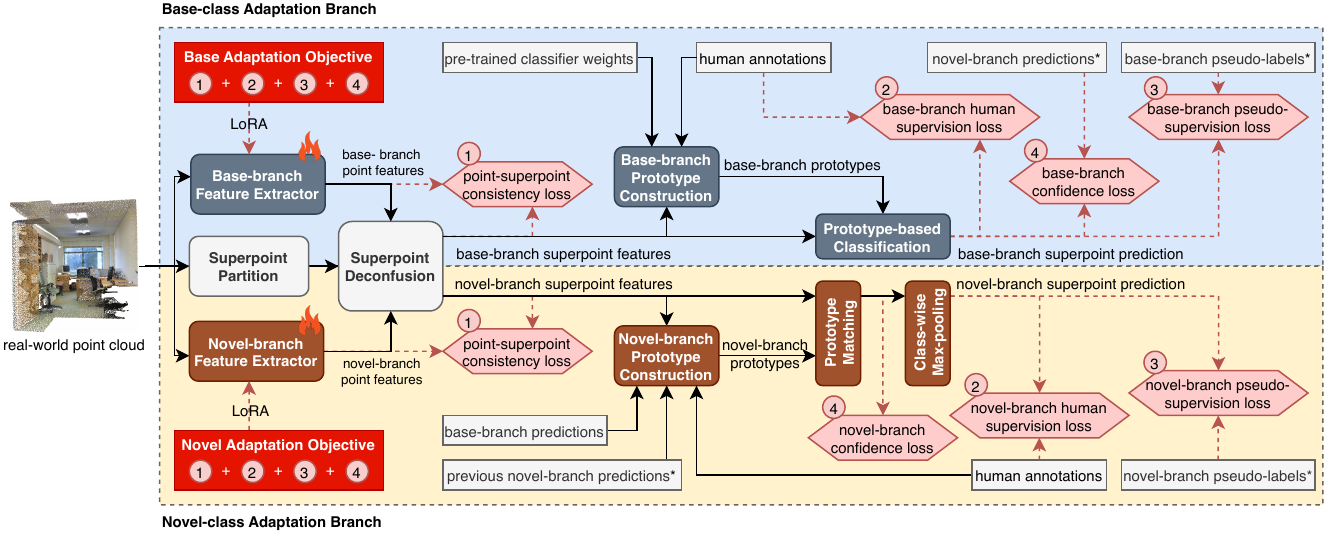}
\end{center}
   \caption{Internal workflows of the base-class adaptation branch (top) and the novel-class adaptation branch (bottom).
* indicates a prediction or pseudo label used only when available.}
\label{fig:dual_branch_adaptation}
\end{figure*}

\subsection{Base-class adaptation branch}
\label{sec:base_branch}

The base-class adaptation branch improves base-class segmentation under domain shift.
As illustrated in Figure~\ref{fig:dual_branch_adaptation} (top), we first construct base-branch prototypes by integrating pre-trained classifier weights with scene-specific prototypes derived from annotated superpoints.
Using these prototypes, we obtain superpoint-level predictions over the training label space $\mathcal C_{\mathrm{tr}}$.
Then, we adapt the feature extractor by minimizing a superpoint-based adaptation objective to extend point-level supervision to local regions and encourage feature compactness within each superpoint.
Finally, we match adapted point features with base-branch prototypes to obtain point-level predictions.

\textbf{Prototype construction.}
The base-class branch constructs prototypes by combining the global knowledge encoded in the pre-trained classifier with local information provided by the current annotations.
Let $y_{b,k}^{A}$ denote the annotated label of superpoint $S_{b,k}$, with $y_{b,k}^{A}=\varnothing$ for unannotated superpoints.
We define $\mathcal K_{b,c}^{\mathrm{ann}}=\{k:y_{b,k}^{A}=c\}$ as the index set of superpoints annotated as class $c\in\mathcal C_{\mathrm{tr}}$.
When this set is not empty, we define the local prototype of class $c$ as 
\begin{equation}
\boldsymbol\rho_{b,c}^{\mathrm{loc}}
=\frac{\sum_{k\in\mathcal K_{b,c}^{\mathrm{ann}}}n_{b,k}\mathbf h_{b,k}}
{\sum_{k\in\mathcal K_{b,c}^{\mathrm{ann}}}n_{b,k}},
\label{eq:base_local_prototype}
\end{equation}
where $n_{b,k}$ ensures that points within different annotated superpoints contribute equally to the local prototype.
We then combine the local prototype with the corresponding pre-trained classifier weight $\mathbf w_c$ to obtain the base-branch prototype:
\begin{equation}
\boldsymbol\rho_{b,c}
=
\begin{cases}
\eta_b\boldsymbol\rho_{b,c}^{\mathrm{loc}}+(1-\eta_b)\mathbf w_c,
& \mathcal K_{b,c}^{\mathrm{ann}}\neq\emptyset,\\
\mathbf w_c,
& \text{otherwise},
\end{cases}
\label{eq:base_prototype}
\end{equation}
where $\eta_b\in[0,1]$ balances scene-specific information and pre-trained class knowledge.
For classes without annotations, we directly use the corresponding pre-trained classifier weights as their prototypes.
The prototypes are recomputed as the branch features change during adaptation.
We backpropagate through the local prototypes derived from averaged point features to optimize the LoRA parameters.

\textbf{Superpoint prediction.}
We obtain superpoint predictions by comparing superpoint features with base-branch prototypes using cosine similarity.
For superpoint $S_{b,k}$, the probability of class $c\in\mathcal C_{\mathrm{tr}}$ is obtained by applying softmax to the scaled similarities:
\begin{equation}
p_{b,k,c}^{\mathrm{sp}}
=
\frac{\exp\!\left(\gamma_b\cos(\mathbf h_{b,k},\boldsymbol\rho_{b,c})\right)}
{\sum_{\ell\in\mathcal C_{\mathrm{tr}}}
\exp\!\left(\gamma_b\cos(\mathbf h_{b,k},\boldsymbol\rho_{b,\ell})\right)},
\label{eq:base_superpoint_prediction}
\end{equation}
where $\gamma_b>0$ is a response scale factor that controls the sharpness of the probability distribution.
The predicted superpoint label is therefore determined by
\begin{equation}
\hat y_{b,k}^{\mathrm{sp}}
=
\arg\max_{c\in\mathcal C_{\mathrm{tr}}}
p_{b,k,c}^{\mathrm{sp}}.
\label{eq:base_superpoint_label}
\end{equation}

\textbf{Base-branch adaptation objective.}
The base-branch adaptation objective consists of four complementary losses, namely the point--superpoint consistency loss, human supervision loss, pseudo-supervision loss, and confidence loss.

The point--superpoint consistency loss exploits the local homogeneity prior of superpoints to encourage feature compactness within each region.
We minimize the cosine distance between each point feature and its corresponding superpoint feature:
\begin{equation}
\mathcal L_b^{\mathrm{sp}}
=
\frac{1}{N}
\sum_{i=1}^{N}
\left[
1-\cos\!\left(
\mathbf f_{b,i},
\mathbf h_{b,\pi_b(i)}
\right)
\right].
\label{eq:superpoint_consistency}
\end{equation}

The human supervision loss extends sparse point annotations to the corresponding superpoints.
Only annotations belonging to the training label space provide valid class supervision for the base branch.
We define $\mathcal K_b^{\mathrm{hitl}}=\{k:y_{b,k}^{A}\in\mathcal C_{\mathrm{tr}}\}$ as the index set of these superpoints and apply size-weighted cross-entropy:
\begin{equation}
\mathcal L_b^{\mathrm{hitl}}
=
-
\frac{
\sum_{k\in\mathcal K_b^{\mathrm{hitl}}}
n_{b,k}\log p_{b,k,y_{b,k}^{A}}^{\mathrm{sp}}
}{
\sum_{k\in\mathcal K_b^{\mathrm{hitl}}}
n_{b,k}
}.
\label{eq:base_human_supervision}
\end{equation}

The pseudo-supervision loss supplements sparse annotations with high-confidence point-level pseudo-labels from the previous dual-branch iteration.
The pseudo-label generation procedure is detailed in Section~\ref{sec:pseudo_labels}.
We convert point-level pseudo-labels, including $\varnothing$, into superpoint-level labels by voting within each current superpoint, with human annotations overriding the voted result where available.
The resulting pseudo-label of superpoint $S_{b,k}$ is denoted by $y_{b,k}^{P}$.
We retain superpoints whose pseudo labels belong to $\mathcal C_{\mathrm{tr}}$, forming $\mathcal K_b^{\mathrm{psup}}=\{k:y_{b,k}^{P}\in\mathcal C_{\mathrm{tr}}\}$.
The pseudo-supervision loss is defined as
\begin{equation}
\mathcal L_b^{\mathrm{psup}}
=
-
\frac{
\sum_{k\in\mathcal K_b^{\mathrm{psup}}}
n_{b,k}\log p_{b,k,y_{b,k}^{P}}^{\mathrm{sp}}
}{
\sum_{k\in\mathcal K_b^{\mathrm{psup}}}
n_{b,k}
}.
\label{eq:base_pseudo_supervision}
\end{equation}
This loss is set to zero when point-level pseudo-labels are unavailable or $\mathcal K_b^{\mathrm{psup}}=\emptyset$.

The confidence loss encourages decisive class predictions through entropy minimization.
However, applying this constraint to all superpoints could reinforce incorrect assignments of novel-class regions to training classes.
We therefore restrict confidence regularization to regions identified as non-novel by the previous novel-branch predictions.
To align these predictions with the current base-branch partition, we propagate the previous novel-branch superpoint labels to points and vote within each current base-branch superpoint.
Let $\mathcal K_b^{\mathrm{conf}}$ denote the index set of superpoints whose voted label is the auxiliary non-novel class.
For superpoint $S_{b,k}$, the normalized prediction entropy is defined as
\begin{equation}
H_{b,k}
=
-\frac{
\sum_{c\in\mathcal C_{\mathrm{tr}}}
p_{b,k,c}^{\mathrm{sp}}
\log p_{b,k,c}^{\mathrm{sp}}
}{
\log|\mathcal C_{\mathrm{tr}}|
}.
\label{eq:base_prediction_entropy}
\end{equation}
The confidence loss is then computed as the size-weighted average entropy over the selected superpoints:
\begin{equation}
\mathcal L_b^{\mathrm{conf}}
=
\frac{
\sum_{k\in\mathcal K_b^{\mathrm{conf}}}
n_{b,k}H_{b,k}
}{
\sum_{k\in\mathcal K_b^{\mathrm{conf}}}
n_{b,k}
}.
\label{eq:base_confidence}
\end{equation}
This loss is set to zero when previous novel-branch predictions are unavailable or $\mathcal K_b^{\mathrm{conf}}=\varnothing$.

The overall base-branch adaptation objective is
\begin{equation}
\begin{aligned}
\mathcal L_b
={}&
\lambda_b^{\mathrm{sp}}\mathcal L_b^{\mathrm{sp}}
+
\lambda_b^{\mathrm{hitl}}\mathcal L_b^{\mathrm{hitl}}
+
\lambda_b^{\mathrm{psup}}\mathcal L_b^{\mathrm{psup}}
+
\lambda_b^{\mathrm{conf}}\mathcal L_b^{\mathrm{conf}},
\end{aligned}
\label{eq:base_objective}
\end{equation}
where the $\lambda$ coefficients balance the four loss terms.
Any loss with an empty averaging set is defined as zero.
We minimize $\mathcal L_b$ by LoRA~\cite{hu-2022-iclr} while keeping the pre-trained weights fixed.

After adaptation, we obtain point-level probabilities $p_{b,i,c}$ by replacing $\mathbf h_{b,k}$ with $\mathbf f_{b,i}$ in Eq.~\eqref{eq:base_superpoint_prediction}.
The predicted point label is the class with the highest probability.

\subsection{Novel-class adaptation branch}
\label{sec:novel_branch}

The novel-class adaptation branch improves novel-class segmentation under domain shift.
As illustrated in Figure~\ref{fig:dual_branch_adaptation} (bottom), we first construct scene-specific novel-branch prototypes for novel classes and an auxiliary non-novel class.
These prototypes provide superpoint-level predictions that distinguish individual novel classes from non-novel regions.
Then, we adapt the feature extractor through a superpoint-based objective to improve class discrimination and encourage local feature compactness.
Finally, we obtain point-level predictions by matching the adapted point features with the novel-branch prototypes and aggregating their responses by class.

\textbf{Prototype construction.}
The novel branch constructs prototypes for novel classes and an auxiliary non-novel class $c_{\mathrm{non}}$.
The prototypes for novel classes are constructed based on human annotations.
Let $y_{n,k}^{A}$ denote the annotated label of superpoint $S_{n,k}$, with $y_{n,k}^{A}=\varnothing$ for unannotated superpoints.
For each novel class $c\in\mathcal C_n$, we define $\mathcal K_{n,c}^{\mathrm{ann}}=\{k:y_{n,k}^{A}=c\}$ as the index set of its annotated superpoints.
The corresponding prototype is computed as
\begin{equation}
\boldsymbol\rho_{n,c}
=
\frac{
\sum_{k\in\mathcal K_{n,c}^{\mathrm{ann}}}
n_{n,k}\mathbf h_{n,k}
}{
\sum_{k\in\mathcal K_{n,c}^{\mathrm{ann}}}
n_{n,k}
}.
\label{eq:novel_class_prototype}
\end{equation}

The non-novel class covers regions associated with different base classes and is therefore represented by multiple prototypes.
We propagate the current base-branch superpoint labels to points and vote within each current novel-branch superpoint.
When previous novel-branch predictions are available, we transfer them in the same manner and retain only superpoints identified as non-novel.
Otherwise, all superpoints are retained.
Let $\mathcal K_{n,c}^{\mathrm{non}}$ denote the index set of retained superpoints whose voted base-branch label is $c\in\mathcal C_{\mathrm{tr}}$.
For each nonempty set, we construct an auxiliary prototype using the novel-branch features:
\begin{equation}
\boldsymbol\rho_{n,\mathrm{non}}^{(c)}
=
\frac{
\sum_{k\in\mathcal K_{n,c}^{\mathrm{non}}}
n_{n,k}\mathbf h_{n,k}
}{
\sum_{k\in\mathcal K_{n,c}^{\mathrm{non}}}
n_{n,k}
}.
\label{eq:novel_non_novel_prototype}
\end{equation}
These auxiliary prototypes form $\mathcal R_{\mathrm{non}}=\{\boldsymbol\rho_{n,\mathrm{non}}^{(c)}:c\in\mathcal C_{\mathrm{tr}},\,\mathcal K_{n,c}^{\mathrm{non}}\neq\emptyset\}$ and share the same label $c_{\mathrm{non}}$.
The complete novel-branch prototype set is $\mathcal R_n=\{\boldsymbol\rho_{n,c}:c\in\mathcal C_n\}\cup\mathcal R_{\mathrm{non}}$.
These prototypes are recomputed as the branch features and auxiliary predictions change during adaptation.
As in the base branch, we backpropagate through prototype construction during adaptation.

\textbf{Superpoint prediction.}
We obtain class responses by comparing superpoint features with the novel-branch prototypes and applying max pooling to the non-novel prototype responses.
The output space is $\mathcal C_n^{\mathrm{out}}=\mathcal C_n\cup\{c_{\mathrm{non}}\}$ when $\mathcal R_{\mathrm{non}}\neq\emptyset$, and $\mathcal C_n^{\mathrm{out}}=\mathcal C_n$ otherwise.
For superpoint $S_{n,k}$, the response to class $c\in\mathcal C_n^{\mathrm{out}}$ is defined as
\begin{equation}
z_{n,k,c}^{\mathrm{sp}}
=
\begin{cases}
\gamma_n\cos\!\left(
\mathbf h_{n,k},\boldsymbol\rho_{n,c}
\right),
& c\in\mathcal C_n,\\
\displaystyle
\max_{\boldsymbol\rho\in\mathcal R_{\mathrm{non}}}
\gamma_n\cos\!\left(
\mathbf h_{n,k},\boldsymbol\rho
\right),
& c=c_{\mathrm{non}},
\end{cases}
\label{eq:novel_class_response}
\end{equation}
where $\gamma_n>0$ is the response scale factor.
The maximum aggregation allows a superpoint to match the non-novel class through its most compatible auxiliary prototype.
We apply softmax to the class responses to obtain
\begin{equation}
p_{n,k,c}^{\mathrm{sp}}
=
\frac{
\exp\!\left(z_{n,k,c}^{\mathrm{sp}}\right)
}{
\sum_{\ell\in\mathcal C_n^{\mathrm{out}}}
\exp\!\left(z_{n,k,\ell}^{\mathrm{sp}}\right)
}.
\label{eq:novel_superpoint_prediction}
\end{equation}
The predicted superpoint label is therefore determined by
\begin{equation}
\hat y_{n,k}^{\mathrm{sp}}
=
\arg\max_{c\in\mathcal C_n^{\mathrm{out}}}
p_{n,k,c}^{\mathrm{sp}}.
\label{eq:novel_superpoint_label}
\end{equation}

\textbf{Novel-branch adaptation objective.}
The novel-branch adaptation objective is composed of point--superpoint consistency loss, human supervision loss, pseudo-supervision loss and confidence loss.
The point--superpoint consistency loss $\mathcal L_n^{\mathrm{sp}}$ follows Eq.~\eqref{eq:superpoint_consistency} with $b$ replaced by $n$.

The human supervision loss uses novel-class annotations to supervise predictions of individual novel classes and base-class annotations to supervise predictions of the non-novel class.
We align the annotation labels with the novel branch output space through the mapping
\begin{equation}
\varphi_n(c)
=
\begin{cases}
c,
& c\in\mathcal C_n,\\
c_{\mathrm{non}},
& c\in\mathcal C_{\mathrm{tr}},\\
\varnothing,
& c=\varnothing.
\end{cases}
\label{eq:novel_label_mapping}
\end{equation}
We retain superpoints whose mapped annotation labels belong to the current output space, forming $\mathcal K_n^{\mathrm{hitl}}=\{k:\varphi_n(y_{n,k}^{A})\in\mathcal C_n^{\mathrm{out}}\}$.
The human supervision loss is defined as
\begin{equation}
\mathcal L_n^{\mathrm{hitl}}
=
-
\frac{
\sum_{k\in\mathcal K_n^{\mathrm{hitl}}}
n_{n,k}
\log p_{n,k,\varphi_n(y_{n,k}^{A})}^{\mathrm{sp}}
}{
\sum_{k\in\mathcal K_n^{\mathrm{hitl}}}
n_{n,k}
}.
\label{eq:novel_human_supervision}
\end{equation}

The pseudo-supervision loss extends supervision using the point-level pseudo-labels derived from the previous dual-branch iteration.
We obtain the superpoint pseudo-label $y_{n,k}^{P}$ through voting within the current novel-branch superpoints, with human annotations overriding the voted result.
We then apply $\varphi_n$ to the resulting labels and retain superpoints whose mapped labels belong to the current output space, forming $\mathcal K_n^{\mathrm{psup}}=\{k:\varphi_n(y_{n,k}^{P})\in\mathcal C_n^{\mathrm{out}}\}$.
The pseudo-supervision loss is defined as
\begin{equation}
\mathcal L_n^{\mathrm{psup}}
=
-
\frac{
\sum_{k\in\mathcal K_n^{\mathrm{psup}}}
n_{n,k}
\log p_{n,k,\varphi_n(y_{n,k}^{P})}^{\mathrm{sp}}
}{
\sum_{k\in\mathcal K_n^{\mathrm{psup}}}
n_{n,k}
}.
\label{eq:novel_pseudo_supervision}
\end{equation}
When point-level pseudo-labels are unavailable, this loss term is set to zero.

The confidence loss encourages decisive matches between superpoint features and individual prototypes.
We compute this loss before class-wise max pooling so that each non-novel prototype participates separately in confidence regularization.
For superpoint $S_{n,k}$, the matching probability of prototype $\boldsymbol\rho\in\mathcal R_n$ is
\begin{equation}
q_{n,k}(\boldsymbol\rho)
=
\frac{
\exp\!\left(
\gamma_n\cos(\mathbf h_{n,k},\boldsymbol\rho)
\right)
}{
\sum_{\boldsymbol\rho'\in\mathcal R_n}
\exp\!\left(
\gamma_n\cos(\mathbf h_{n,k},\boldsymbol\rho')
\right)
}.
\label{eq:novel_prototype_probability}
\end{equation}
The normalized prototype matching entropy is defined as
\begin{equation}
H_{n,k}
=
-
\frac{
\sum_{\boldsymbol\rho\in\mathcal R_n}
q_{n,k}(\boldsymbol\rho)
\log q_{n,k}(\boldsymbol\rho)
}{
\log|\mathcal R_n|
},
\label{eq:novel_prototype_entropy}
\end{equation}
where $| \mathcal R_n|>1$.
We set $H_{n,k}=0$ when $|\mathcal R_n|=1$.
The confidence loss is then computed as the size-weighted average entropy over all superpoints:
\begin{equation}
\mathcal L_n^{\mathrm{conf}}
=
\frac{
\sum_{k=1}^{K_n}
n_{n,k}H_{n,k}
}{
\sum_{k=1}^{K_n}
n_{n,k}
}.
\label{eq:novel_confidence}
\end{equation}

The overall novel-branch adaptation objective is
\begin{equation}
\begin{aligned}
\mathcal L_n
={}&
\lambda_n^{\mathrm{sp}}\mathcal L_n^{\mathrm{sp}}
+
\lambda_n^{\mathrm{hitl}}\mathcal L_n^{\mathrm{hitl}}
+
\lambda_n^{\mathrm{psup}}\mathcal L_n^{\mathrm{psup}}
+
\lambda_n^{\mathrm{conf}}\mathcal L_n^{\mathrm{conf}},
\end{aligned}
\label{eq:novel_objective}
\end{equation}
where the $\lambda$ coefficients balance the four loss terms.
Any loss with an empty averaging set is defined as zero.
We minimize $\mathcal L_n$ with respect to the LoRA parameters of the novel branch while keeping the pre-trained weights fixed.

After adaptation, we obtain the point-level probabilities $p_{n,i,c}$ based on the adapted point features and updated prototypes following the operations in Eqs.~\eqref{eq:novel_class_response}--\eqref{eq:novel_superpoint_prediction}.
The predicted point label is the class with the highest probability.

\subsection{Pseudo label generation}
\label{sec:pseudo_labels}

Pseudo labels extend supervision beyond the annotated superpoints and connect consecutive dual-branch iterations.
At the end of each dual-branch iteration, we propagate the superpoint predictions of both branches to points as $\bar y_{r,i}=\hat y_{r,\pi_r(i)}^{\mathrm{sp}}$.
The novel branch identifies specific novel classes and the auxiliary non-novel class, while the base branch resolves the latter into pre-trained categories.
We therefore construct a common candidate label:
\begin{equation}
u_i=
\begin{cases}
\bar y_{n,i},&\bar y_{n,i}\in\mathcal C_n,\\
\bar y_{b,i},&\bar y_{n,i}=c_{\mathrm{non}}.
\end{cases}
\label{eq:pseudo_candidate}
\end{equation}
Each branch filters the common candidates using its own uncertainty:
\begin{equation}
\widetilde y_{r,i}=
\begin{cases}
u_i,&H_{r,\pi_r(i)}\le\tau_r,\\
\varnothing,&\text{otherwise},
\end{cases}
\quad r\in\{b,n\},
\label{eq:pseudo_filter}
\end{equation}
where $\tau_r\in[0,1]$ is a branch-specific threshold. 
The base branch uses class entropy $H_{b,k}$ from Eq.~\eqref{eq:base_prediction_entropy}, while the novel branch uses prototype entropy $H_{n,k}$ from Eq.~\eqref{eq:novel_prototype_entropy}.
The resulting point-level pseudo-labels are retained to construct superpoint-level supervision in the next dual-branch iteration, as described in Sections~\ref{sec:base_branch} and~\ref{sec:novel_branch}.

\subsection{Dual-branch prediction fusion}
\label{sec:prediction_fusion}

After the dual-branch iterations are completed, we fuse the point-level probabilities $p_{b,i,c}$ and $p_{n,i,c}$ to obtain open-world segmentation results.
The auxiliary non-novel probability from the novel-class adaptation branch serves as a bridge between the two output spaces for prediction fusion.

For each point, we first rescale the base-branch class probabilities using the non-novel probability from the novel branch and retain the remaining novel-class probabilities to form the fused class scores:
\begin{equation}
s_{i,c}
=
\begin{cases}
\displaystyle
\frac{
p_{n,i,c_{\mathrm{non}}}
}{
\max_{\ell\in\mathcal C_{\mathrm{tr}}}p_{b,i,\ell}
}
p_{b,i,c},
& c\in\mathcal C_{\mathrm{tr}},\\[2mm]
p_{n,i,c},
& c\in\mathcal C_n.
\end{cases}
\label{eq:prediction_fusion}
\end{equation}
The novel branch determines whether a point is assigned to a novel class or the non-novel class.
The base branch determines the specific training class when the non-novel class is selected.
This coordinates the two output spaces without directly comparing base-class and novel-class prototypes.

We then normalize the fused scores over $\mathcal C_{\mathrm{out}}=\mathcal C_{\mathrm{tr}}\cup\mathcal C_n$ to obtain the final class probabilities:
\begin{equation}
p_{i,c}
=
\frac{
s_{i,c}
}{
\sum_{\ell\in\mathcal C_{\mathrm{out}}}s_{i,\ell}
},
\label{eq:fused_probability}
\end{equation}
where the auxiliary non-novel class is excluded from this output space.
The predicted point label is therefore determined by
\begin{equation}
\hat y_i
=
\arg\max_{c\in\mathcal C_{\mathrm{out}}}
p_{i,c}.
\label{eq:final_prediction}
\end{equation}
When no novel class has been introduced, we directly use the base-branch probabilities over $\mathcal C_{\mathrm{tr}}$.
When novel classes are present but $\mathcal R_{\mathrm{non}}=\emptyset$, we directly use the novel-branch probabilities over $\mathcal C_n$.
The resulting segmentation is returned to the user for evaluation and further annotation.


\section{Experiments}

\subsection{Experimental configuration}
\label{sec:experimental_configuration}

\textbf{Datasets and task settings.}
We evaluate HDBA on S3DIS~\cite{armeni-2016-cvpr} and ScanNetv2~\cite{dai-2017-cvpr} under two cross-dataset settings, namely S3DIS $\rightarrow$ ScanNetv2 and ScanNetv2 $\rightarrow$ S3DIS.
The arrow indicates the direction from the training (source) dataset to the test (target) dataset.
To simulate real-world deployment under concurrent domain shift and class mismatch, we pre-train a closed-world segmentation model on all valid classes of the source dataset and integrate it into HDBA for adaptation to the target dataset.
S3DIS comprises 13 semantic classes, while ScanNetv2 contains 20 semantic classes used for semantic segmentation evaluation.
For S3DIS, we use Areas 1--5 for training and Area 6 for testing.
For ScanNetv2, we use the official training split of 1,201 scenes for training and the validation split of 312 scenes for testing.
We map bookcase and clutter in S3DIS to bookshelf and other furniture in ScanNetv2, respectively, and align the remaining shared classes by name.
Both adaptation directions contain nine base classes, with the remaining target classes treated as novel.
This yields 11 novel classes for S3DIS $\rightarrow$ ScanNetv2 and four novel classes for ScanNetv2 $\rightarrow$ S3DIS.

\textbf{Annotator simulation.}
To enable efficient and reproducible evaluation, we simulate human annotations following the one-class-one-click interaction strategy in~\cite{zhang-2026-tcsvt}.
At each interaction round, we select one mis-segmented point from each class with remaining errors and annotate it with its ground-truth label.
Unless otherwise stated, we perform 3 interaction rounds and evaluate the segmentation after each round.
All selected human-in-the-loop methods follow the same annotation rule to generate simulated human annotations based on the current predictions of each method.
We retain accumulated annotations across interaction rounds for the same input point cloud and reinitialize the model from the pre-trained weights for each new input.

\textbf{Implementation details.}
We employ Stratified Transformer (ST)~\cite{lai-2022-cvpr} as the segmentation backbone.
Following the official implementation, we divide each original scene into horizontal $1\,\mathrm{m}\times1\,\mathrm{m}$ blocks and apply grid sampling at a resolution of $0.02\,\mathrm{m}$, retaining at most 20,480 points per block.
We pre-train ST separately on S3DIS and ScanNetv2 for 100 epochs using the Adam optimizer with an initial learning rate of $10^{-3}$.
During testing, to preserve scene context for human evaluation and annotation, we group spatially adjacent blocks from the same scene into point clouds containing up to 16 blocks for S3DIS and 32 blocks for ScanNetv2.
Each grouped point cloud serves as the unit for human-in-the-loop annotation.

We apply LoRA to all linear layers in the feature extractor of each branch, with a rank of 32 and a scaling parameter $\alpha=128$.
The two branches are optimized independently using the Adam optimizer.
Within each interaction round, we employ 3 dual-branch iterations with a learning rate of $5\times10^{-3}$ and 5 dual-branch iterations with a learning rate of $10^{-3}$ for S3DIS $\rightarrow$ ScanNetv2 and ScanNetv2 $\rightarrow$ S3DIS, respectively.
Within each dual-branch iteration, we optimize the base branch before the novel branch, with 2 parameter updates per branch.

For both datasets, the graph partitioning regularization weight and minimum initial superpoint size are set to 1.0 and 10 points, respectively.
We set the prototype fusion weight to $\eta_b=0.1$ and the response scale factors to $\gamma_b=\gamma_n=10$.
Both branches use the same loss weights, with $\lambda_r^{\mathrm{sp}}=10$, $\lambda_r^{\mathrm{hitl}}=1$, $\lambda_r^{\mathrm{psup}}=0.5$, and $\lambda_r^{\mathrm{conf}}=10$ for $r\in\{b,n\}$.
The base-branch pseudo-label threshold is $\tau_b=0.5$, while the novel-branch threshold is $\tau_n=0.2$ for S3DIS $\rightarrow$ ScanNetv2 and $\tau_n=0.1$ for the reverse direction.

\textbf{Evaluation metrics.}
We compute class-wise intersection over union (IoU) by accumulating intersections and unions between predictions and ground truth over all test inputs.
We report mean IoU for base classes ($\mathrm{mIoU}_b$), novel classes ($\mathrm{mIoU}_n$), and all test classes ($\mathrm{mIoU}_a$).
We also report the harmonic mean of base-class and novel-class mIoU ($\mathrm{mIoU}_h$) to assess their performance balance.

\textbf{Comparison methods.}
The comparison methods include Tent~\cite{wang-2021-iclr}, SAR~\cite{niu-2023-iclr}, OSTTA~\cite{lee-2023-iccv}, ISSR~\cite{zhang-2026-eaai}, and HOW-Seg~\cite{zhang-2026-tcsvt}.
Tent, SAR, and OSTTA are representative test-time adaptation (TTA) methods that update pre-trained models using unlabeled test data to mitigate domain shifts.
To align these methods with the human-in-the-loop setting, we augment their original adaptation objectives with cross-entropy supervision from accumulated base-class annotations.
The adaptation and supervision losses receive equal weights.
We report their performance after adaptation with and without human annotations.
ISSR refines closed-world point cloud segmentation by combining supervision from corrective clicks with selective entropy regularization.
To align the optimization scheme with HDBA, we implement the optimization-based comparison methods within a common LoRA-based adaptation pipeline.
We use a learning rate of $10^{-3}$ and perform 6 and 10 parameter updates per interaction round on ScanNetv2 and S3DIS, respectively, matching the number of updates in each HDBA branch.
Since these methods retain the pre-trained label space and do not support class expansion, we focus on their base-class segmentation performance.
HOW-Seg enables joint segmentation of base and novel classes through sparse point-level annotations on the test point cloud without parameter updates.
All methods use the same pre-trained model within each cross-dataset setting, with its initial predictions serving as the common baseline.

\begin{table*}[!t]
    \centering
    \footnotesize
    \renewcommand{\arraystretch}{0.8}
    \caption{Quantitative comparison under both cross-dataset settings.
    -- in the Round column indicates test-time adaptation without human annotations.}
    \label{tab:cross_dataset_method_comparison}
    \setlength{\tabcolsep}{3pt}
    \begin{tabular}{@{}lc*{8}{c}@{}}
        \toprule
        \multirow{2}{*}{\textbf{Method}}
        & \multirow{2}{*}{\textbf{Round}}
        & \multicolumn{4}{c}{\textbf{S3DIS $\rightarrow$ ScanNetv2 (\%)}}
        & \multicolumn{4}{c}{\textbf{ScanNetv2 $\rightarrow$ S3DIS (\%)}} \\
        \cmidrule(lr){3-6}
        \cmidrule(lr){7-10}
        &
        & $\mathrm{mIoU}_b$ & $\mathrm{mIoU}_n$
        & $\mathrm{mIoU}_a$ & $\mathrm{mIoU}_h$
        & $\mathrm{mIoU}_b$ & $\mathrm{mIoU}_n$
        & $\mathrm{mIoU}_a$ & $\mathrm{mIoU}_h$ \\
        \midrule
        Baseline & --
        & 31.55 & 0.00 & 14.20 & 0.00
        & 49.81 & 0.00 & 34.48 & 0.00 \\
        \midrule
        \multirow{4}{*}{Tent~\cite{wang-2021-iclr}} & --
        & 33.74 & 0.00 & 15.18 & 0.00
        & 52.19 & 0.00 & 36.13 & 0.00 \\
        & 1
        & 45.62 & 0.00 & 20.53 & 0.00
        & 66.13 & 0.00 & 45.79 & 0.00 \\
        & 2
        & 54.27 & 0.00 & 24.42 & 0.00
        & 72.37 & 0.00 & 50.10 & 0.00 \\
        & 3
        & 59.75 & 0.00 & 26.89 & 0.00
        & 76.52 & 0.00 & 52.97 & 0.00 \\
        \midrule
        \multirow{4}{*}{SAR~\cite{niu-2023-iclr}} & --
        & 34.17 & 0.00 & 15.37 & 0.00
        & 50.96 & 0.00 & 35.28 & 0.00 \\
        & 1
        & 45.70 & 0.00 & 20.56 & 0.00
        & 64.03 & 0.00 & 44.33 & 0.00 \\
        & 2
        & 54.48 & 0.00 & 24.52 & 0.00
        & 68.32 & 0.00 & 47.30 & 0.00 \\
        & 3
        & 58.55 & 0.00 & 26.35 & 0.00
        & 67.61 & 0.00 & 46.81 & 0.00 \\
        \midrule
        \multirow{4}{*}{OSTTA~\cite{lee-2023-iccv}} & --
        & 34.90 & 0.00 & 15.70 & 0.00
        & 50.75 & 0.00 & 35.13 & 0.00 \\
        & 1
        & 46.00 & 0.00 & 20.70 & 0.00
        & 65.31 & 0.00 & 45.21 & 0.00 \\
        & 2
        & 53.91 & 0.00 & 24.26 & 0.00
        & 70.95 & 0.00 & 49.12 & 0.00 \\
        & 3
        & 59.31 & 0.00 & 26.69 & 0.00
        & 72.93 & 0.00 & 50.49 & 0.00 \\
        \midrule
        \multirow{3}{*}{ISSR~\cite{zhang-2026-eaai}} & 1
        & 45.82 & 0.00 & 20.62 & 0.00
        & 65.78 & 0.00 & 45.54 & 0.00 \\
        & 2
        & 54.69 & 0.00 & 24.61 & 0.00
        & 70.81 & 0.00 & 49.02 & 0.00 \\
        & 3
        & 60.39 & 0.00 & 27.18 & 0.00
        & 73.25 & 0.00 & 50.71 & 0.00 \\
        \midrule
        \multirow{3}{*}{HOW-Seg~\cite{zhang-2026-tcsvt}} & 1
        & 43.31 & 27.60 & 34.67 & 33.71
        & 60.55 & 26.15 & 49.97 & 36.53 \\
        & 2
        & 49.48 & 38.56 & 43.48 & 43.34
        & 66.06 & 42.81 & 58.91 & 51.96 \\
        & 3
        & 56.32 & 45.17 & 50.19 & 50.13
        & 69.40 & 50.91 & 63.71 & 58.73 \\
        \midrule
        \multirow{3}{*}{HDBA (ours)} & 1
        & 49.20 & 44.84 & 46.80 & 46.92
        & 69.53 & 47.51 & 62.75 & 56.45 \\
        & 2
        & 55.79 & 53.79 & 54.69 & 54.77
        & 76.31 & 60.45 & 71.43 & 67.46 \\
        & 3
        & \textbf{61.20} & \textbf{59.22}
        & \textbf{60.11} & \textbf{60.19}
        & \textbf{78.55} & \textbf{68.14}
        & \textbf{75.35} & \textbf{72.98} \\
        \bottomrule
    \end{tabular}
\end{table*}

\subsection{Quantitative results}
\label{sec:quantitative_results}
Table~\ref{tab:cross_dataset_method_comparison} presents the quantitative results under the two cross-dataset settings.
The baseline achieves $\mathrm{mIoU}_{a}$ of 14.20\% and 34.48\% in the two settings, respectively, with zero novel-class mIoU since its output space is restricted to the training classes.
Under the adopted interaction protocol, HDBA achieves the highest $\mathrm{mIoU}_{a}$ and $\mathrm{mIoU}_{h}$ among the compared methods at all three interaction rounds in both directions.
After three rounds, HDBA achieves $\mathrm{mIoU}_{a}$ of 60.11\% and 75.35\% on S3DIS $\rightarrow$ ScanNetv2 and ScanNetv2 $\rightarrow$ S3DIS, respectively, outperforming HOW-Seg by 9.92 and 11.64 percentage points.
The corresponding improvements in $\mathrm{mIoU}_{h}$ are 10.06 and 14.25 percentage points.
These results demonstrate the effectiveness of HDBA in adapting pre-trained segmentation models under concurrent domain shift and class mismatch.

For base-class segmentation, HDBA achieves the highest $\mathrm{mIoU}_{b}$ at every interaction round in both directions.
The three TTA methods provide modest improvements without annotations, while incorporating corrective clicks substantially improves their performance.
ISSR also achieves competitive base-class performance by combining corrective supervision with selective entropy regularization.
HOW-Seg improves upon the baseline but achieves lower base-class mIoU than the annotation-assisted TTA methods and ISSR.
Its fixed feature extractor limits its ability to adapt learned representations to the shifted test distribution.
These results show that HDBA maintains competitive base-class adaptation while extending the prediction space to novel classes.

For novel-class segmentation, HDBA consistently outperforms HOW-Seg at all three interaction rounds in both directions.
After the first interaction round, HDBA exceeds HOW-Seg in $\mathrm{mIoU}_{n}$ by 17.24 and 21.36 percentage points on S3DIS $\rightarrow$ ScanNetv2 and ScanNetv2 $\rightarrow$ S3DIS, respectively.
After three rounds, HDBA achieves $\mathrm{mIoU}_{n}$ of 59.22\% and 68.14\%, maintaining advantages of 14.05 and 17.23 percentage points over HOW-Seg.
In some cases, the novel-class segmentation performance of HDBA even approaches its base-class performance, as observed on S3DIS $\rightarrow$ ScanNetv2.
HOW-Seg relies on fixed pre-trained features that are not explicitly optimized for novel-class discrimination.
HDBA addresses this limitation by adapting feature representations through the novel-class branch to improve feature separability among novel classes.
These results support the combined use of branch-specific adaptation and prediction coordination for novel-class segmentation under domain shift.


\begin{figure*}[!t]
\begin{center}
\includegraphics[width=0.9\linewidth]{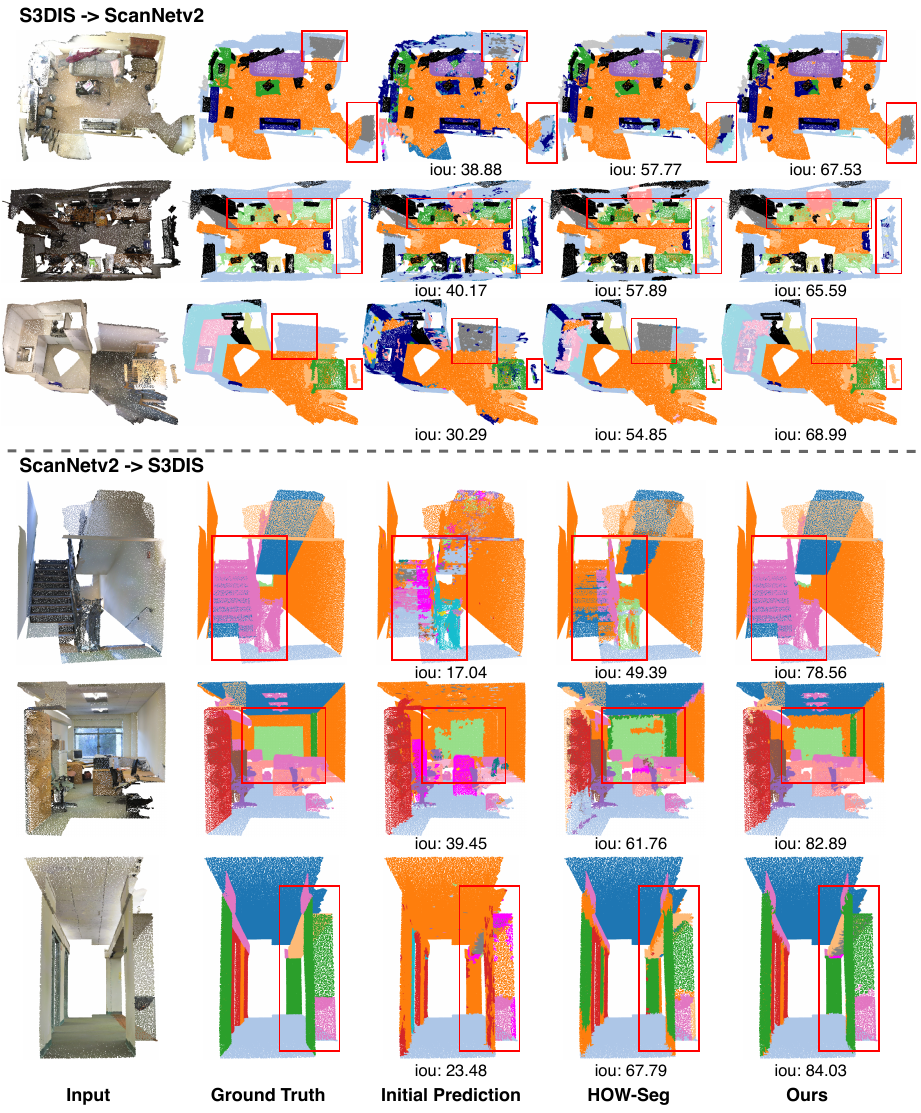}
\end{center}
\caption{Qualitative comparison on both cross-dataset settings.
HOW-Seg and HDBA results are obtained after three interaction rounds.}
\label{fig:quali_round}
\end{figure*}

\begin{figure*}[!t]
\begin{center}
\includegraphics[width=\linewidth]{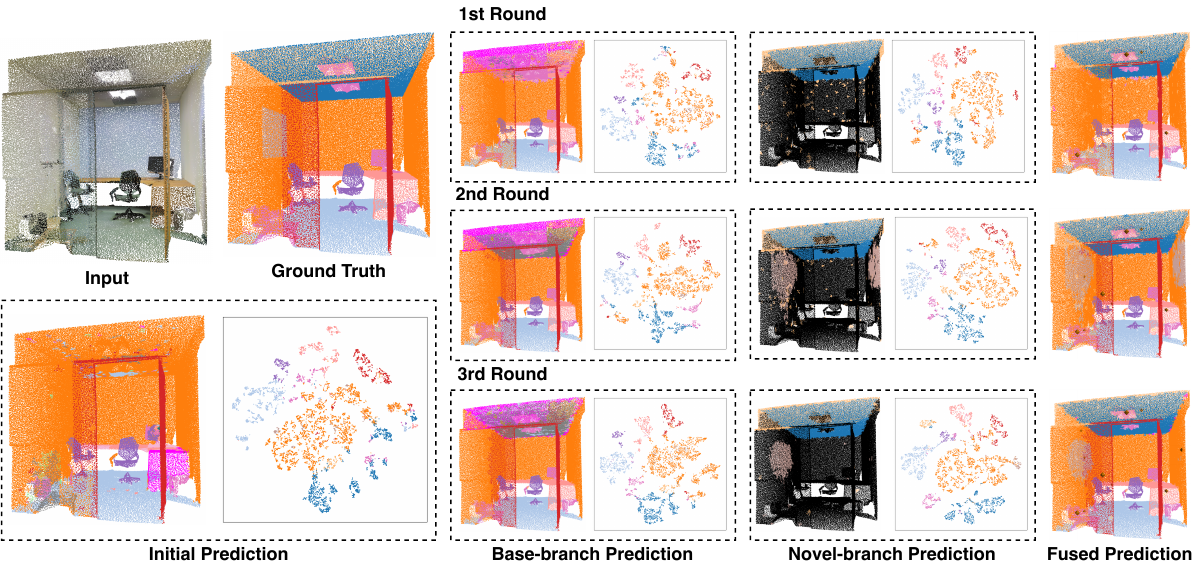}
\end{center}
\caption{Dual-branch predictions and t-SNE feature visualizations across interaction rounds on ScanNetv2 $\rightarrow$ S3DIS.
We mark accumulated point-level annotations on the fused predictions with regular octahedra.
Points predicted as the auxiliary non-novel class are colored black in the novel-branch predictions.}
\label{fig:quali_hitl_s3dis}
\end{figure*}

\subsection{Qualitative results}
\label{sec:qualitative_results}

Figure~\ref{fig:quali_round} compares the initial baseline predictions with the results obtained by HDBA and HOW-Seg after three interaction rounds under both cross-dataset settings.
The initial predictions exhibit substantial segmentation errors, since the baseline model assigns novel-class regions to training categories and misclassifies many base-class regions due to domain shift.
HOW-Seg improves these predictions by incorporating novel-class knowledge, but noticeable class confusion remains due to its reliance on fixed pre-trained features.
HDBA produces more accurate and consistent predictions for both base and novel classes, with closer agreement with the ground truth.
These comparisons provide visual support for the effectiveness of HDBA in adapting closed-world models to real-world environments.

Figure~\ref{fig:quali_hitl_s3dis} presents the dual-branch predictions and feature embeddings on ScanNetv2 $\rightarrow$ S3DIS, together with the fused predictions and accumulated point-level annotations provided by a real user.
We mark the locations of human annotations with regular octahedra.
As annotations accumulate, the base branch produces more coherent base-class predictions, while the novel branch better distinguishes individual novel classes from non-novel regions.
The fused predictions consequently show fewer semantic errors and become more consistent with the ground truth.
The t-SNE plots further reveal different feature adaptation patterns in the two branches.
In the base branch, features of base classes gradually form compact clusters separated from each other, whereas novel-class features do not exhibit clear class separation.
In the novel branch, features of novel classes form increasingly compact and distinct clusters, while base-class features also form multiple clusters that become separated from the novel-class clusters.
These feature patterns are consistent with the combined adaptation objectives, which couple semantic supervision with local feature consistency and confidence regularization.
The point--superpoint consistency loss promotes feature consistency in local regions, while the confidence loss further encourages intra-cluster compactness and inter-cluster separation.
These observations illustrate how branch-specific feature adaptation and prediction fusion support joint base-class and novel-class segmentation during human-in-the-loop adaptation.

\begin{figure*}[!t]
\begin{center}
\includegraphics[width=0.9\linewidth]{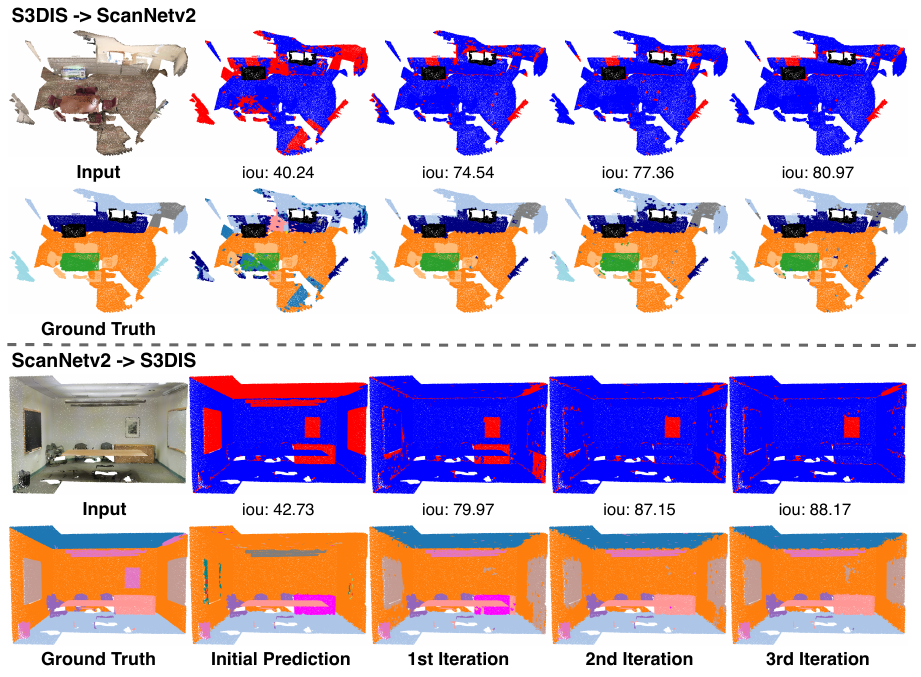}
\end{center}
\caption{Prediction evolution over dual-branch iterations within a single interaction round on both cross-dataset settings.
Error maps show incorrect and correct predictions in red and blue, respectively.}
\label{fig:quali_iterations}
\end{figure*}

Figure~\ref{fig:quali_iterations} shows how the segmentation results evolve over dual-branch iterations within a single interaction round.
We use error maps to visualize changes in misclassified regions.
The initial predictions misclassify novel-class regions since the pre-trained model cannot recognize classes outside the training label space.
In the first iteration, human annotations enable the recognition of novel classes, but limited feature separability still leads to noisy and inconsistent predictions.
As the two adaptation branches operate alternately, their feature representations and class prototypes are progressively refined, producing fused predictions more consistent with the ground truth.
These results illustrate progressive refinement during alternating adaptation with branch-specific objectives and exchanged auxiliary predictions.

\begin{table*}[!t]
    \centering
    \footnotesize
    \caption{Ablation study of dual-branch adaptation and superpoints.}
    \label{tab:dual_branch_ablation}
    \renewcommand{\arraystretch}{0.8}
    \setlength{\tabcolsep}{3pt}
    \begin{tabular}{@{}lc*{8}{c}@{}}
        \toprule
        \multirow{2}{*}{\textbf{Method}}
        & \multirow{2}{*}{\textbf{Round}}
        & \multicolumn{4}{c}{\textbf{S3DIS $\rightarrow$ ScanNetv2 (\%)}}
        & \multicolumn{4}{c}{\textbf{ScanNetv2 $\rightarrow$ S3DIS (\%)}} \\
        \cmidrule(lr){3-6}
        \cmidrule(lr){7-10}
        &
        & $\mathrm{mIoU}_b$ & $\mathrm{mIoU}_n$
        & $\mathrm{mIoU}_a$ & $\mathrm{mIoU}_h$
        & $\mathrm{mIoU}_b$ & $\mathrm{mIoU}_n$
        & $\mathrm{mIoU}_a$ & $\mathrm{mIoU}_h$ \\
        \midrule
        Baseline & --
        & 31.55 & 0.00 & 14.20 & 0.00
        & 49.81 & 0.00 & 34.48 & 0.00 \\
        \midrule
        \multirow{3}{*}{\shortstack[l]{Point-based\\variant}} & 1
        & 41.77 & 26.33 & 33.28 & 32.30
        & 63.61 & 25.23 & 51.81 & 36.14 \\
        & 2
        & 46.15 & 40.54 & 43.07 & 43.16
        & 69.11 & 37.45 & 59.37 & 48.57 \\
        & 3
        & 49.37 & 47.06 & 48.10 & 48.19
        & 74.42 & 44.38 & 65.18 & 55.60 \\
        \midrule
        \multirow{3}{*}{\shortstack[l]{Dual-branch\\variant}} & 1
        & 48.74 & 40.44 & 44.18 & 44.21
        & 67.46 & 43.34 & 60.04 & 52.78 \\
        & 2
        & 52.48 & 46.48 & 49.18 & 49.30
        & 71.16 & 52.70 & 65.48 & 60.55 \\
        & 3
        & 54.53 & 51.06 & 52.62 & 52.74
        & 73.41 & 59.55 & 69.15 & 65.76 \\
        \midrule
        \multirow{3}{*}{\shortstack[l]{Single-branch\\variant A}} & 1
        & 41.94 & 34.77 & 38.00 & 38.02
        & 38.69 & 35.31 & 37.65 & 36.92 \\
        & 2
        & 52.18 & 45.02 & 48.24 & 48.34
        & 60.18 & 50.06 & 57.06 & 54.66 \\
        & 3
        & 58.45 & 51.36 & 54.55 & 54.68
        & 67.13 & 57.88 & 64.28 & 62.16 \\
        \midrule
        \multirow{3}{*}{\shortstack[l]{Single-branch\\variant B}} & 1
        & 17.85 & 15.91 & 16.78 & 16.82
        & 0.14 & 19.86 & 6.21 & 0.29 \\
        & 2
        & 20.59 & 18.06 & 19.20 & 19.24
        & 1.10 & 21.06 & 7.24 & 2.09 \\
        & 3
        & 23.84 & 19.49 & 21.45 & 21.45
        & 4.02 & 21.54 & 9.41 & 6.78 \\
        \midrule
        \multirow{3}{*}{HDBA (ours)} & 1
        & 49.20 & 44.84 & 46.80 & 46.92
        & 69.53 & 47.51 & 62.75 & 56.45 \\
        & 2
        & 55.79 & 53.79 & 54.69 & 54.77
        & 76.31 & 60.45 & 71.43 & 67.46 \\
        & 3
        & \textbf{61.20} & \textbf{59.22}
        & \textbf{60.11} & \textbf{60.19}
        & \textbf{78.55} & \textbf{68.14}
        & \textbf{75.35} & \textbf{72.98} \\
        \bottomrule
    \end{tabular}
\end{table*}

\subsection{Ablation study}
\label{sec:ablation_study}

\textbf{Effect of superpoints.}
To evaluate the contribution of superpoints, we construct a point-based variant that performs prototype construction, pseudo-label generation, and loss computation at the point level.
The point--superpoint consistency loss is removed.

As shown in Table~\ref{tab:dual_branch_ablation}, HDBA outperforms this variant across all interaction rounds in both directions.
After three rounds, HDBA outperforms the point-based variant in $\mathrm{mIoU}_{a}$ by 12.01 and 10.17 percentage points on S3DIS $\rightarrow$ ScanNetv2 and ScanNetv2 $\rightarrow$ S3DIS, respectively.
These gains indicate the benefits of superpoint-based formulation in HDBA.
In prototype construction, superpoints aggregate regional features rather than relying on individual annotated points, providing more robust and representative class prototypes.
In pseudo-label generation, superpoints exploit geometric priors to provide locally consistent pseudo-labels for optimization in the next dual-branch iteration.
In loss computation, superpoints extend sparse supervision to local regions and encourage local feature compactness through point--superpoint consistency.

\begin{table*}[!t]
    \centering
    \footnotesize
    \caption{Ablation study of the adaptation losses after one interaction round.}
    \label{tab:ablation_loss}
    \setlength{\tabcolsep}{3pt}
    \renewcommand{\arraystretch}{0.8}
    \begin{tabular}{@{}ccc*{8}{c}@{}}
        \toprule
        \multicolumn{3}{c}{\textbf{Loss terms}}
        & \multicolumn{4}{c}{\textbf{S3DIS $\rightarrow$ ScanNetv2 (\%)}}
        & \multicolumn{4}{c}{\textbf{ScanNetv2 $\rightarrow$ S3DIS (\%)}} \\
        \cmidrule(lr){1-3}
        \cmidrule(lr){4-7}
        \cmidrule(lr){8-11}
        $\mathcal{L}^{\mathrm{conf}}$
        & $\mathcal{L}^{\mathrm{psup}}$
        & $\mathcal{L}^{\mathrm{sp}}$
        & $\mathrm{mIoU}_b$ & $\mathrm{mIoU}_n$
        & $\mathrm{mIoU}_a$ & $\mathrm{mIoU}_h$
        & $\mathrm{mIoU}_b$ & $\mathrm{mIoU}_n$
        & $\mathrm{mIoU}_a$ & $\mathrm{mIoU}_h$ \\
        \midrule
        \xmark & \xmark & \xmark
        & 39.30 & 33.94 & 36.35 & 36.42
        & 61.49 & 44.03 & 56.12 & 51.31 \\
        \xmark & \xmark & \cmark
        & 47.41 & 39.68 & 43.16 & 43.20
        & 63.32 & 45.76 & 57.92 & 53.13 \\
        \xmark & \cmark & \xmark
        & 42.12 & 33.97 & 37.63 & 37.60
        & 62.55 & 43.13 & 56.57 & 51.05 \\
        \xmark & \cmark & \cmark
        & 48.46 & 38.77 & 43.13 & 43.08
        & 63.76 & 46.28 & 58.38 & 53.63 \\
        \cmark & \xmark & \xmark
        & 46.09 & 43.90 & 44.89 & 44.97
        & 68.64 & 44.98 & 61.36 & 54.35 \\
        \cmark & \xmark & \cmark
        & 48.54 & 43.90 & 45.99 & 46.10
        & 68.35 & 43.37 & 60.67 & 53.07 \\
        \cmark & \cmark & \xmark
        & 45.28 & 44.07 & 44.61 & 44.67
        & \textbf{69.60} & 44.84 & 61.98 & 54.54 \\
        \cmark & \cmark & \cmark
        & \textbf{49.20} & \textbf{44.84}
        & \textbf{46.80} & \textbf{46.92}
        & 69.53 & \textbf{47.51}
        & \textbf{62.75} & \textbf{56.45} \\
        \bottomrule
    \end{tabular}
\end{table*}

\textbf{Effect of dual-branch adaptation.}
To evaluate the dual-branch design, we construct a dual-branch variant and two single-branch variants.
The dual-branch variant follows the same pipeline as HDBA but uses a shared feature extractor across the two branches.
Two single-branch variants use one feature extractor and directly classify all classes in a joint output space.
Variant A constructs scene-specific prototypes for all classes from human-annotated superpoints.
Variant B combines pre-trained classifier weights with scene-specific prototypes for training classes and constructs scene-specific prototypes for novel classes based on human annotations.

Table~\ref{tab:dual_branch_ablation} shows that HDBA outperforms the dual-branch variant with a shared feature extractor across all interaction rounds in both directions.
After three rounds, HDBA exceeds this variant in $\mathrm{mIoU}_{a}$ by 7.49 and 6.20 percentage points on S3DIS $\rightarrow$ ScanNetv2 and ScanNetv2 $\rightarrow$ S3DIS, respectively.
The corresponding gains in $\mathrm{mIoU}_{b}$ are 6.67 and 5.14 percentage points, while those in $\mathrm{mIoU}_{n}$ reach 8.16 and 8.59 percentage points.
These results support the use of independent feature extractors to accommodate the different adaptation requirements of base and novel classes.

HDBA also outperforms both single-branch variants across all interaction rounds in both directions.
After three rounds, HDBA exceeds variant A in $\mathrm{mIoU}_{a}$ by 5.56 and 11.07 percentage points on S3DIS $\rightarrow$ ScanNetv2 and ScanNetv2 $\rightarrow$ S3DIS, respectively.
Variant B exhibits substantially lower performance, with base-class mIoU falling to 4.02\% on ScanNetv2 $\rightarrow$ S3DIS.
Variant A omits the pre-trained classifier weights from its prototype construction, whereas variant B places classifier-based and annotation-derived prototypes in direct competition.
These results support the dual-branch design, which preserves pre-trained class knowledge while accommodating prototype discrepancies between base and novel classes.

\textbf{Effect of loss terms in the adaptation objective.}
To preserve the human-in-the-loop setting, we retain the human supervision loss and evaluate different combinations of the remaining losses.
Each loss term is enabled or disabled simultaneously in both branches.
Table~\ref{tab:ablation_loss} reports the results after one interaction round.
With human supervision alone, HDBA achieves $\mathrm{mIoU}_{a}$ of 36.35\% and 56.12\% on S3DIS $\rightarrow$ ScanNetv2 and ScanNetv2 $\rightarrow$ S3DIS, respectively.
The complete adaptation objective increases these values to 46.80\% and 62.75\%, demonstrating the benefit of the additional losses.

The confidence loss encourages decisive predictions through entropy minimization.
Adding this loss to human supervision improves $\mathrm{mIoU}_{a}$ by 8.54 and 5.24 percentage points, respectively.
Conversely, removing it from the complete objective reduces $\mathrm{mIoU}_{a}$ by 3.67 and 4.37 percentage points.

The pseudo-supervision loss improves adaptation by transferring high-confidence predictions between consecutive dual-branch iterations.
Adding this loss to human supervision improves $\mathrm{mIoU}_{a}$ by 1.28 and 0.45 percentage points in the two directions, respectively.
Conversely, removing it from the complete objective decreases $\mathrm{mIoU}_{a}$ by 0.81 and 2.08 percentage points.
These results support transferring semantic supervision across iterations to reinforce human guidance and extend supervision.

The point--superpoint consistency loss regularizes feature adaptation by exploiting the local homogeneity prior of superpoints.
Adding this loss to human supervision improves $\mathrm{mIoU}_{a}$ by 6.81 and 1.80 percentage points in the two directions, respectively.
Conversely, removing it from the complete objective reduces $\mathrm{mIoU}_{a}$ by 2.19 and 0.77 percentage points.
By encouraging feature similarity within superpoints, this loss complements semantic supervision and promotes locally consistent predictions.

\begin{table*}[!t]
    \centering
    \footnotesize
    \caption{Ablation study of trainable parameters.}
    \label{tab:ablation_params}
    \renewcommand{\arraystretch}{0.8}
    \setlength{\tabcolsep}{2pt}
    \begin{tabular}{@{}lc*{9}{c}@{}}
        \toprule
        \multirow{2}{*}{\textbf{Method}}
        & \multirow{2}{*}{\textbf{Round}}
        & \multicolumn{4}{c}{\textbf{S3DIS $\rightarrow$ ScanNetv2 (\%)}}
        & \multicolumn{4}{c}{\textbf{ScanNetv2 $\rightarrow$ S3DIS (\%)}}
        & \multirow{2}{*}{\shortstack{\textbf{Trainable}\\\textbf{parameters}}} \\
        \cmidrule(lr){3-6}
        \cmidrule(lr){7-10}
        &
        & $\mathrm{mIoU}_b$ & $\mathrm{mIoU}_n$
        & $\mathrm{mIoU}_a$ & $\mathrm{mIoU}_h$
        & $\mathrm{mIoU}_b$ & $\mathrm{mIoU}_n$
        & $\mathrm{mIoU}_a$ & $\mathrm{mIoU}_h$
        & \\
        \midrule
        Baseline & --
        & 31.55 & 0.00 & 14.20 & 0.00
        & 49.81 & 0.00 & 34.48 & 0.00
        & -- \\
        \midrule
        \multirow{3}{*}{\shortstack[l]{BN-only\\variant}} & 1
        & 35.85 & 30.89 & 33.12 & 33.18
        & 52.51 & 32.16 & 46.25 & 39.89
        & \multirow{3}{*}{480} \\
        & 2
        & 37.67 & 34.19 & 35.76 & 35.85
        & 53.59 & 36.20 & 48.24 & 43.22
        & \\
        & 3
        & 38.77 & 35.09 & 36.74 & 36.83
        & 54.43 & 36.74 & 48.98 & 43.87
        & \\
        \midrule
        \multirow{3}{*}{\shortstack[l]{Full-parameter\\variant}} & 1
        & 47.88 & 44.44 & 45.99 & 46.10
        & 68.20 & 46.30 & 61.46 & 55.15
        & \multirow{3}{*}{3.92\,M} \\
        & 2
        & 54.52 & 55.15 & 54.87 & 54.83
        & 72.72 & 56.00 & 67.58 & 63.28
        & \\
        & 3
        & 58.47 & \textbf{61.80} & \textbf{60.30} & 60.09
        & 76.47 & 63.42 & 72.45 & 69.34
        & \\
        \midrule
        \multirow{3}{*}{HDBA (ours)} & 1
        & 49.20 & 44.84 & 46.80 & 46.92
        & 69.53 & 47.51 & 62.75 & 56.45
        & \multirow{3}{*}{0.74\,M} \\
        & 2
        & 55.79 & 53.79 & 54.69 & 54.77
        & 76.31 & 60.45 & 71.43 & 67.46
        & \\
        & 3
        & \textbf{61.20} & 59.22 & 60.11 & \textbf{60.19}
        & \textbf{78.55} & \textbf{68.14}
        & \textbf{75.35} & \textbf{72.98}
        & \\
        \bottomrule
    \end{tabular}
\end{table*}

\textbf{Effect of trainable parameters.}
To evaluate the effectiveness of LoRA, we compare HDBA with two variants that optimize different parameter sets.
The BN-only variant follows common practice in TTA by optimizing only the affine parameters of batch-normalization (BN) layers while keeping the remaining parameters frozen.
The full-parameter variant follows interactive segmentation refinement methods~\cite{zhang-2026-eaai,liu-2026-eccv} and optimizes all parameters of the segmentation model.
Table~\ref{tab:ablation_params} reports their segmentation performance and trainable parameter counts.

Although the BN-only variant requires only 480 trainable parameters, its segmentation performance remains substantially below other alternatives.
From the second to the third interaction round, its $\mathrm{mIoU}_{a}$ increases by only 0.98 and 0.74 percentage points on S3DIS $\rightarrow$ ScanNetv2 and ScanNetv2 $\rightarrow$ S3DIS, respectively.
These results suggest that BN-only updates provide insufficient capacity to adapt both base-class and novel-class representations under concurrent domain shift and class mismatch.

Full-parameter adaptation provides greater flexibility but does not consistently improve segmentation.
After three interaction rounds on S3DIS $\rightarrow$ ScanNetv2, the full-parameter variant achieves comparable overall mIoU to HDBA, but its base-class mIoU is 2.73 percentage points lower.
On ScanNetv2 $\rightarrow$ S3DIS, HDBA outperforms this variant across all metrics at every interaction round.
By freezing the pre-trained models and updating low-rank parameters, HDBA retains sufficient flexibility for base-class adaptation and novel-class discrimination while using under 19\% of the trainable parameters of the full-parameter variant.
These results support the effectiveness of LoRA in parameter-efficient adaptation while maintaining competitive performance.

\textbf{Generalization to different backbones.}
To evaluate the generalization of HDBA to different segmentation backbones, we replace ST~\cite{lai-2022-cvpr} with PointNet++ (PN++)~\cite{qi-2017-nips}, DGCNN~\cite{wang-2019-tog}, and Point Transformer (PT)~\cite{zhao-2021-iccv} under the S3DIS $\rightarrow$ ScanNetv2 setting.
We follow the main experimental configuration without backbone-specific adjustments.
Table~\ref{tab:ablation_backbone} reports the initial results and the results after each interaction round.

\begin{table*}[!t]
    \centering
    \footnotesize
    \caption{Results of HDBA with different segmentation backbones on
    S3DIS $\rightarrow$ ScanNetv2.
    Columns within each backbone indicate interaction rounds, where
    -- denotes the pre-trained baseline.}
    \label{tab:ablation_backbone}
    \setlength{\tabcolsep}{3pt}
    \renewcommand{\arraystretch}{0.8}
    \begin{tabular}{@{}l*{12}{c}@{}}
        \toprule
        \multirow{2}{*}{\textbf{Metric (\%)}}
        & \multicolumn{4}{c}{\textbf{PN++}~\cite{qi-2017-nips}}
        & \multicolumn{4}{c}{\textbf{DGCNN}~\cite{wang-2019-tog}}
        & \multicolumn{4}{c}{\textbf{PT}~\cite{zhao-2021-iccv}} \\
        \cmidrule(lr){2-5}
        \cmidrule(lr){6-9}
        \cmidrule(lr){10-13}
        & -- & 1 & 2 & 3
        & -- & 1 & 2 & 3
        & -- & 1 & 2 & 3 \\
        \midrule
        $\mathrm{mIoU}_b$
        & 15.86 & 28.31 & 32.82 & 35.40
        & 14.64 & 32.38 & 38.10 & 41.60
        & 20.27 & 39.73 & 46.98 & 51.35 \\
        $\mathrm{mIoU}_n$
        & 0.00 & 30.39 & 36.03 & 39.26
        & 0.00 & 35.71 & 42.57 & 44.47
        & 0.00 & 37.14 & 48.67 & 56.17 \\
        $\mathrm{mIoU}_a$
        & 7.14 & 29.45 & 34.58 & 37.53
        & 6.59 & 34.21 & 40.56 & 43.18
        & 9.12 & 38.31 & 47.91 & 54.00 \\
        $\mathrm{mIoU}_h$
        & 0.00 & 29.31 & 34.35 & 37.23
        & 0.00 & 33.97 & 40.21 & 42.99
        & 0.00 & 38.39 & 47.81 & 53.65 \\
        \bottomrule
    \end{tabular}
\end{table*}

HDBA consistently improves base-class segmentation and enables novel-class segmentation across all backbones, with further gains as human interaction proceeds.
After three interaction rounds, HDBA achieves $\mathrm{mIoU}_a$ of 37.53\%, 43.18\%, and 54.00\% with PN++, DGCNN, and PT, respectively.
The corresponding gains over the initial predictions are 30.39, 36.59, and 44.88 percentage points, respectively.
These consistent improvements across point-based (PN++), graph-based (DGCNN), and transformer-based (PT) architectures demonstrate the generalization of HDBA to different backbones.
The different performance gains across backbones suggest that the effectiveness of adaptation also depends on the underlying feature representations.

\section{Conclusion and future work}
\label{sec:conclusion}

In this paper, we presented HDBA for human-in-the-loop point cloud semantic segmentation under concurrent domain shift and class mismatch.
HDBA separates base-class and novel-class adaptation to accommodate their different learning requirements and reduce mutual interference.
Its prediction fusion mechanism alleviates bias caused by prototype discrepancies through an auxiliary non-novel class probability.
Superpoint-based objectives extend sparse supervision to local regions and regularize feature distributions.
Evaluation on bidirectional adaptation between S3DIS and ScanNetv2 demonstrates gains in both base-class and novel-class segmentation, with ablation studies validating the contributions of the core designs.
HDBA therefore provides a practical way to reuse pre-trained closed-world models in real-world environments where both data distributions and semantic categories change during deployment.

Despite these advancements, HDBA still has certain limitations.
First, the current protocol assumes that every novel class receives at least one annotation in the first interaction round, placing responsibility for novel class discovery on the user.
Future work will investigate active strategies to help users identify informative regions and reduce the need for complete first-round class coverage.
Second, the current superpoint deconfusion process depends on human annotations to identify and subdivide semantically mixed superpoints.
Future work will explore efficient strategies that automatically refine superpoint partitions using adapted features to improve semantic consistency and reduce reliance on human annotations.
Finally, HDBA also incurs computational costs from alternating dual-branch adaptation.
Adaptive stopping criteria and selective branch updates are promising directions for reducing redundant computation.

\section*{CRediT authorship contribution statement}
\textbf{Peng Zhang}: Writing -- original draft, Methodology, Investigation, Conceptualization, Software.
\textbf{Yixin Gu}: Visualization, Validation, Data curation.
\textbf{Jinsheng Sun}: Supervision, Conceptualization.
\textbf{Weiqing Li}: Formal analysis, Resources.
\textbf{Zhiyong Su}: Writing – review \& editing, Supervision, Project administration.

\section*{Declaration of generative AI and AI-assisted technologies in the manuscript preparation process}
During the preparation of this work the authors used ChatGPT in order to improve clarity and readability. 
After using this tool, the authors reviewed and edited the content as needed and take full responsibility for the content of the publication.

\section*{Declaration of competing interest}
The authors declare that they have no known competing financial interests or personal relationships that could have appeared to influence the work reported in this paper.

\section*{Data availability}
Data will be made available on request.

\section*{Acknowledgements}
This work was supported by the National Key Research and Development Program of China under Grant 2022QY0102.



\bibliographystyle{elsarticle-num} 
\bibliography{cas-refs.bib}



%
%
%
\end{document}